\documentclass[10pt,twocolumn,letterpaper]{article}

 \usepackage[preprint]{cvpr} 
\usepackage{subcaption}

\usepackage{array}
\usepackage[table]{xcolor}
\usepackage{amsmath,amssymb,graphicx,float,tabularx}
\usepackage{multirow}
\newcolumntype{H}{>{\setbox0=\hbox\bgroup}c<{\egroup}@{}}

\definecolor{cvprblue}{rgb}{0.21,0.49,0.74}
\usepackage[pagebackref,breaklinks,colorlinks,allcolors=cvprblue]{hyperref}
\usepackage{algpseudocode}
\usepackage{algorithm}
\def\confName{CVPR}
\def\confYear{2027}
\newcommand{\ours}[1][]{C-Looped-DiT}

\title{C-Looped-DiTs: Compressed Looped Diffusion Transformers for Efficient Text-to-Image Synthesis}

\author{Shufan Li$^{1}$, Akash Gokul$^{3}$, Konstantinos Kallidromitis$^{2}$, Aditya Grover$^{1}$ \\
$^1$UCLA~~$^2$Panasonic~~$^3$NVIDIA \\
}

\begin{document}
\maketitle
\begin{abstract}
Looped Diffusion Transformers (Looped-DiTs) have shown considerable potential in text-to-image generation tasks. By iteratively applying the same transformer blocks in a recurrent manner, a looped diffusion transformer can generate higher-quality images than vanilla diffusion transformers by progressively refining its own internal representations before making a final prediction. Despite their strong performance, Looped-DiTs are inefficient, as each extra loop adds new compute overheads. To address this challenge, we propose Compressed Looped Diffusion Transformers (C-Looped-DiTs). Instead of looping all tokens directly, C-Looped-DiTs compress the image tokens before the loop operation and decompress them after the loop operation, greatly reducing the computational overhead of each additional loop. The compression modules employ an entropy-based region grouping policy that prioritizes compressing low-complexity regions that benefit little from extra looped refinement passes. Using Looped-DiT-B/16 as the base model,  C-Looped-DiT-B/16 achieves comparable performance on text-to-image generation benchmarks such as GenEval, DPG and SpatialGenEval while reducing the total compute by 40\% during sampling. These results establish  C-Looped-DiT as an effective and efficient method for building image generation models.

\end{abstract}    
\section{Introduction}
\label{sec:intro}

\begin{figure}
    \centering
    \includegraphics[width=1.0\linewidth]{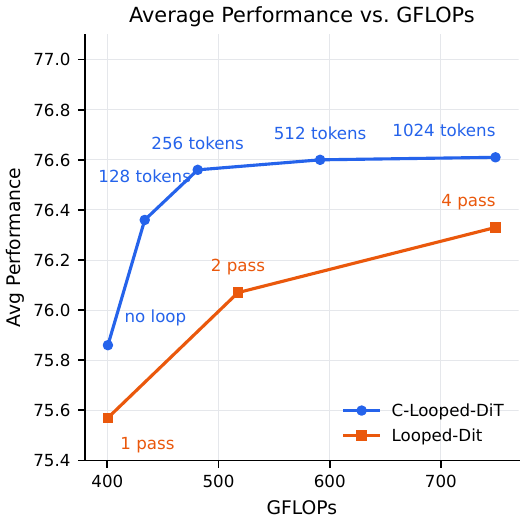}
    \caption{\textbf{Compute-Quality Tradeoff of \ours~Compared with the Looped-DiT Baseline.} We report the average normalized scores on the GenEval, SpatialGenEval, and DPG benchmarks, as well as GFLOPs per denoising step. Looped-DiT achieves a compute-quality tradeoff by varying the loop count. By contrast, \ours~achieves this tradeoff by varying the token budget, achieving comparable performance while reducing the compute cost by over 40\%.}
    \label{fig:teaser}
\end{figure}

Diffusion transformers (DiTs) \cite{peebles2023scalable} have achieved considerable success in text-to-image generation. From large frontier models \cite{wu2025qwen,flux2024,esser2024scaling-sd3} to on-device small models \cite{hu2026snapgen++}, the DiT architecture has proven to be highly effective across a wide range of model sizes and application scenarios.

It is widely recognized in the literature that DiT performance scales with compute cost \cite{liang2026scaling,ravishankar2025scaling,yin2025towards}. Larger models that are deeper and wider lead to stronger prompt-alignment capabilities and better image fidelity. Given a fixed-size model, increasing the number of denoising steps per generated image improves image quality. Several recent works have explored other means of scaling inference-time compute, such as latent search, chain-of-thought reasoning, and self-reflection \cite{li2025reflect,zhuo2025reflection,jiang2025t2i}. By spending more compute per generated image, these methods can improve text-to-image performance without increasing the model size.

Most recently, looped diffusion transformers (Looped-DiTs) \cite{chng2026looped} have offered a new axis of compute scaling. Unlike vanilla DiTs, Looped-DiTs recurrently apply the same set of transformer blocks over multiple loops to progressively refine their internal representations before predicting the final output. This approach increases the depth of the computation graph without materially increasing the number of transformer layers or model parameters, making it a more efficient alternative to naively scaling model depth.

Despite showing promising results, Looped-DiTs can be suboptimal because they introduce substantial compute overhead compared with non-recurrent baselines. In particular, Looped-DiTs encode an image into a 2D grid of patches, and each loop continuously refines the internal representations at all spatial positions in a uniform manner, by repeatedly applying the same set of transformer blocks to all patches. However, such a distribution of compute is suboptimal because different image regions have varying levels of complexity and generation difficulty. For instance, foreground details such as facial expressions may require considerable compute to reach high quality, while background areas such as skies and walls are easier to generate and may not benefit from additional refinement computation. (\cref{fig:observation}) This leaves considerable room for improvement.

To address this limitation and make Looped-DiTs more efficient, we propose Compressed Looped Diffusion Transformers (C-Looped-DiTs). Unlike vanilla Looped-DiTs, C-Looped-DiTs incorporate a token compression mechanism for the looped layers to reduce per-loop compute overhead. In particular, after the initial dense loop, subsequent loops allocate compute in a spatially non-uniform manner, assigning less compute to low-complexity regions. We denote this design as compressed loops. Before the first compressed loop, we adopt a token compression module that adaptively compresses adjacent low-complexity patches into a single token while preserving high-complexity patches. After the last compressed loop, we incorporate a decompression module that performs the reverse operation by restoring the compressed representation to the original 2D grid. This design allows C-Looped-DiTs to process significantly fewer tokens in compressed loops while still retaining the benefits of looped refinement.

Through extensive experiments, we show that C-Looped-DiTs achieve competitive image quality on the GenEval, DPG and SpatialGenEval benchmarks compared with the dense Looped-DiT-B/16 baseline, while reducing inference compute cost, measured in FLOPs, by 40\%. These results demonstrate that C-Looped-DiTs can serve as a simple and effective optimization for looped diffusion transformers in text-to-image generation.
\section{Related Work}

\subsection{Looped Transformers}

Looped transformers were first developed for language modeling. Universal Transformers \cite{dehghani2018universal} and ALBERT \cite{lan2019albert} pioneered the concept of looped transformers by sharing parameters across different computation depths. Recent works have scaled looped transformers to large language models (LLMs) \cite{zhu2025scaling,saunshi2025reasoning,bae2025relaxed}. These works have demonstrated that looped transformers can be an efficient alternative to vanilla transformers at scale, particularly for reasoning tasks. More recent works, such as LoopedMDMs \cite{lee2026looped} and ALoDLM \cite{lee2026looped}, have extended looping to diffusion language models. ELT \cite{goyal2026elt} first explored adopting looped transformers for visual generation tasks. Looped-DiT \cite{chng2026looped} further scales this approach to large-scale text-to-image generation. Our proposed \ours~builds on these works and explores ways to optimize the compute overhead of looped computations.

\subsection{Efficient Diffusion Transformers}

Early works on text-to-image models \cite{artgan2018,podell2023sdxl,rombach2022high} largely adopted the U-Net architecture. More recent works have adopted the Diffusion Transformer (DiT) architecture \cite{peebles2023scalable,esser2024scaling-sd3,li2024omniflow,flux2024,shin2025exploring}, which demonstrates superior performance and scalability. The quadratic self-attention operation in transformer layers has proven to be a major compute bottleneck, and many works have sought to mitigate it through more efficient architectures and kernels. EDiT \cite{becker2025edit} and SANA \cite{xie2025sana} replace vanilla attention with linear attention. Sparse Context \cite{parihar2026keep} and MaskDiT \cite{zheng2023fast} drop tokens in the conditioning context and output image to reduce the sequence length in self-attention. Dimba \cite{fei2024dimba} combines quadratic transformer layers with linear Mamba layers to build an efficient hybrid architecture. DyDiT \cite{zhao2025dynamic} adopts a dynamic-width design to flexibly reduce redundant compute across different denoising steps. \ours~extends these works through architectural innovations tailored to the looped DiT architecture.

\subsection{Token Compression}

Unlike text tokens, which are discrete and encode non-overlapping semantics, image tokens are continuous embeddings representing visual signals and are known to exhibit considerable redundancy across adjacent tokens \cite{xing2024pyramiddrop,tong2026flowcut,fang2026prune}. The token compression literature \cite{shao2025survey} studies how to reduce computational costs by compressing visual tokens with minimal sacrifice in performance. Early works in this domain focused on visual understanding tasks, exploring a diverse range of common downsampling algorithms, such as bilinear sampling \cite{li2024llava}, average pooling \cite{zhang2024llava}, and convolution with learnable kernels \cite{seeley2025honeybee}. Subsequent works explored more sophisticated, non-uniform compression methods through similarity-based token merging \cite{bolya2022token}, content-aware token selection \cite{zhang2024sparsevlm}, and query-based pooling \cite{jian2023bootstrapping}. Several recent works have explored applying these token compression methods to visual generation tasks \cite{bolya2023token,chang2026sparsedit}. Concurrent with this work, BudgetPix \cite{kara2026budgetpix} explored complexity-based compression for pixel diffusion models. \ours~uniquely studies token compression in the context of looped transformers.
\begin{figure}
    \centering
    \includegraphics[width=1.0\linewidth]{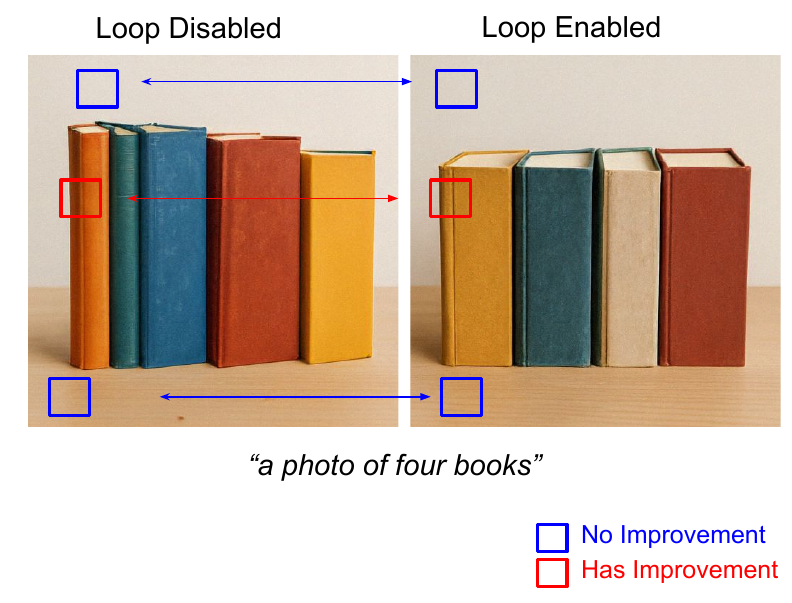}
    \caption{\textbf{Non-uniform Improvements of Looped-DiTs.} We show examples of vanilla Looped-DiTs with looping disabled and enabled. While looped generation improves upon non-looped generation, the improvements are not spatially uniform. This observation motivates the non-uniform allocation of compute in \ours. Results are sampled from the same checkpoint using identical random seeds.}
    \label{fig:observation}
\end{figure}

\section{Method}

\begin{figure*}
    \centering
    \includegraphics[width=1.0\linewidth]{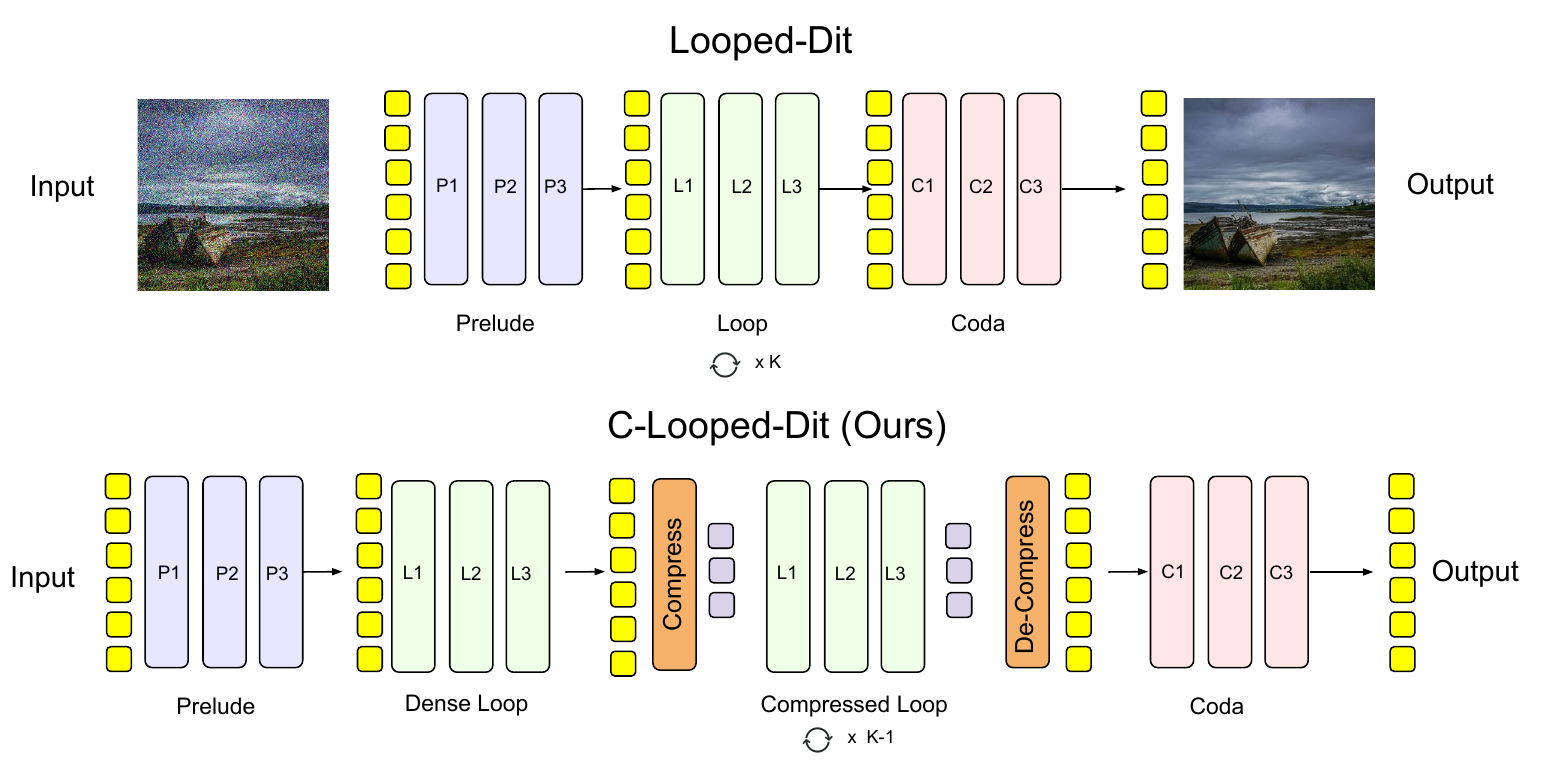}
    \caption{\textbf{Architecture of \ours.} (Top) Vanilla Looped-DiT splits its transformer layers into three groups: prelude, loop, and coda. The hidden states are first processed by the prelude layers once, then by the loop layers repeatedly for $K$ iterations, and finally by the coda layers to obtain the final output. (Bottom) Compared with Looped-DiT, \ours~incorporates a token compression module and a token decompression module. After the initial dense loop, the tokens are compressed before being passed to subsequent refinement loops. After the final loop, the tokens are restored by the decompression module before being passed to the coda layers.}
    \label{fig:explainer}
\end{figure*}

\subsection{Looped Diffusion Transformer}

A vanilla transformer first patchifies an input $x_\text{in}$ of size $H\times W$ into $T=\frac{HW}{p^2}$ continuous tokens $h_{\text{in}}=[h_1,h_2,..h_T]^T\in \mathbb{R}^{T\times d}$, where $p$ is the patch size and $d$ is the hidden size of the transformer. A sequence of $L$ transformer blocks $F^1...F^L: \mathbb{R}^{T\times d}\rightarrow \mathbb{R}^{T\times d}$ is then sequentially applied to the initial hidden state $h^{0}$ according to the relation

\begin{equation}
    h^0 =h_{\text{in}} ;\quad h^{l}=F^l(h^{l-1});\quad  h_{\text{out}} = h^L
\end{equation}

Finally, an output projection unpatchifies the last hidden state $h^{l}$ to obtain the output $x_{\text{out}}$. In Looped-DiTs, the transformer layers are grouped into three parts: the prelude layers $P=(P_1,P_2,..)$, the looped layers $L=(L_1,L_2,..)$, and the coda layers $C=(C_1,C_2,...)$. The initial hidden state $h^0$ is obtained by first applying the prelude layers $P$. The looped layers $L$ are then recurrently applied $K$ times, followed by the coda layers.

\begin{equation}
\begin{aligned}
h^{0} &= P(h_{\mathrm{in}}),\\
h^{k} &= L(h^{k-1}), \qquad k=1,\ldots,K,\\
h_{\text{out}} &= C(h^{K}).
\end{aligned}
\end{equation}

Similarly, a final output projection unpatchifies $h_{\text{out}}$ to obtain the output $x_{\text{out}}$. This design is shown in \cref{fig:explainer} (Top).

\textbf{Non-Uniform Improvement Analysis.} A key advantage of Looped-DiTs is that later loops continuously refine the internal states of earlier loops, leading to self-correction and quality improvements. However, such improvements are not spatially uniform. Intuitively, ``simple'' regions, such as backgrounds and simple textures, should be easier to generate and require less computation, while more complex regions, such as structured objects and human faces, may benefit from iterative refinement and self-correction. \cref{fig:observation} illustrates one such example. Given the same model checkpoint, initial noise, and the prompt \textit{``a photo of four books''}, enabling looping makes the image more natural and improves prompt alignment by correcting the five books in the loop-disabled sample to four books. However, many regions, such as the wall and desk surfaces, barely change, suggesting that it may be suboptimal to spend substantial compute refining these regions. This observation serves as the key motivation for \ours.

\subsection{Compressed Looped Diffusion Transformer}

Based on the observation of non-uniform improvements in Looped-DiTs, we propose \ours, which dynamically allocates refinement compute based on region complexity. Instead of treating all $K$ loops identically, we distinguish between the first ``initial pass'' and subsequent ``refinement passes'' in the loop body. For the initial pass, we keep the design of vanilla Looped-DiTs unchanged. For the refinement passes, we incorporate dynamic compute allocation by compressing low-complexity regions.

In particular, given the hidden state $h^{1} = L(h^0)$ after the initial dense pass, we introduce a compression module that compresses $h^{1}\in\mathbb{R}^{T\times d}$ into $q^{1}\in\mathbb{R}^{S\times d}$, where $0<S<T$. This reduces compute by decreasing the sequence length from $T$ to $S$ in subsequent refinement passes. We then recurrently apply $L$ to this compressed sequence. After the final loop, we decompress the sequence $q^{K}$ back to its original sequence length to obtain $h^K$, which is then passed to the coda layers. The architectural design is illustrated in \cref{fig:explainer} (Bottom). The process is formally defined as follows:

\begin{equation}
\begin{aligned}
h^{0} &= P(h_{\mathrm{in}})\\ \quad
h^{1} &=L (h^0)\\
q^{1} &= \text{Compress}(h^q)
\\
q^{k} &= L(q^{k-1}), \qquad k=2,\ldots,K,\\
 h^{K} &= \text{De-Compress}(q^K,q^1,h^1) \\
 h_{\text{out}} &= C(h^{K}).
\end{aligned}
\end{equation}

Crucially, the input to the decompression module also includes $h^1$, the hidden states after the initial dense pass. This skip connection is added to facilitate training and prevent information loss due to compression.

We design the compression module to prioritize compressing adjacent low-complexity patches while preserving high-complexity patches. There are two key design choices: which regions should be compressed together into a single token, and how to implement neural modules that map the original tokens into compressed tokens.
\begin{figure*}[ht]
    \centering
    \includegraphics[width=0.8\linewidth]{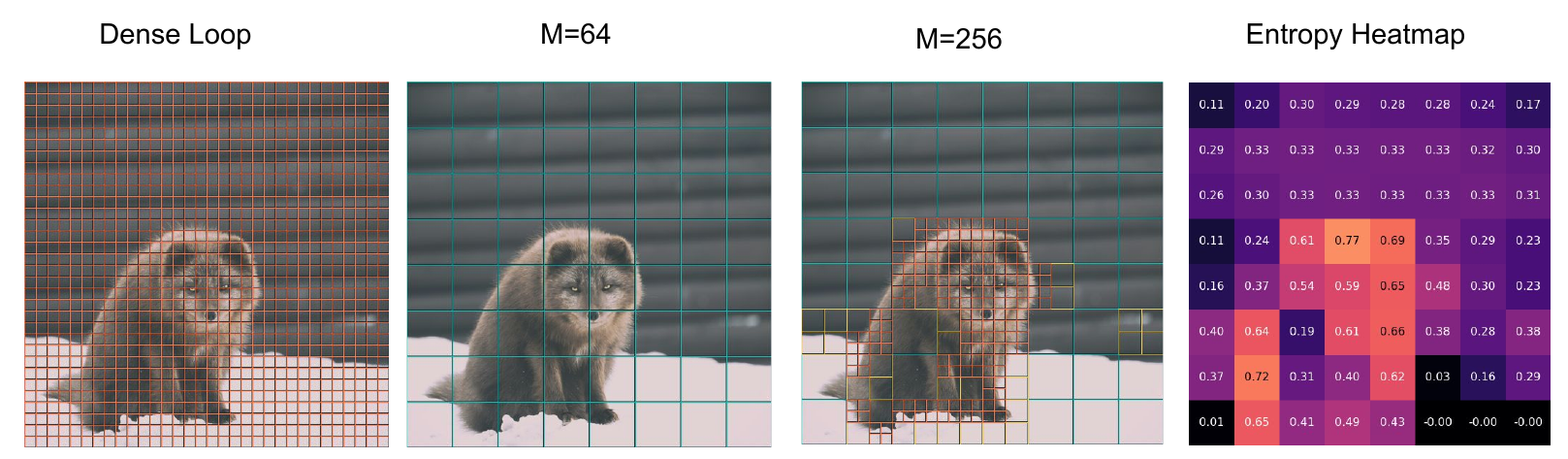}
    \caption{\textbf{Design of Entropy-Based Region Grouping.} Given the original image, we visualize the dense grid without compression and the compressed grids with token budgets $M=64$ and $M=256$. In particular, $M=64$ effectively corresponds to uniform downsampling, while $M=256$ allocates additional compute to high-complexity regions. We also visualize the entropy heatmap of the image, showing that entropy is an effective measure of region complexity.}
    \label{fig:entropy_grid}
\end{figure*}
\subsection{Entropy-Based Region Grouping}
\label{sec:pooling}

We achieve complexity-aware region grouping by using patch entropy as a surrogate metric. Given an image patch $y$ of size $p\times p$, let $y_{i,j}$ denote the average value of the RGB channels in the range [0,255]. We compute the entropy by assigning these values to 8 consecutive buckets $B_1,..B_8$, which correspond to the ranges [0,31], [32,63], etc. We then construct a probability vector $b$ based on the empirical frequency of pixels, with

\begin{equation}
    b_k=\frac{\sum_{i,j}\mathbf{I}\{y_{i,j}\in B_k\}}{p^2}
\end{equation}

We can then compute patch entropy $H(y)=-\sum_{i=1}^8b_i\log b_i$. Intuitively, low-complexity regions, such as solid colors, gradients, skies, water, and sand, tend to have small RGB variations, resulting in probability mass concentrated in a few buckets and low entropy. By contrast, more complex regions, such as faces and edges, tend to have higher color variance, leading to a probability vector whose mass is distributed across multiple bins, resulting in higher entropy. Hence, we can achieve complexity-aware compression by merging adjacent low-entropy regions.

Given a token budget $M$, we start with an aggressive average-pooling baseline by downsampling the patches to an $8\times8$ grid, which corresponds to 64 region tokens. We then allocate the remaining tokens by constructing a quadtree based on patch entropy in a greedy manner. Specifically, we iteratively find the region with the highest entropy and split it into $2\times2$ subregions. The first split increases the token count from 64 to 67, and each subsequent split adds three region tokens. This process is repeated until the token budget $M$ is reached.

\cref{fig:entropy_grid} illustrates this process. When $M=64$, we obtain an $8\times8$ grid, and the regions are effectively represented by uniform average pooling. As we increase the token budget to $M=128$ and $M=256$, some high-complexity regions in the images are restored to the original dense grid. We also visualize the entropy heatmap on the $8\times8$ grid, which shows that entropy is an effective metric for region complexity, as it correctly emphasizes key areas such as the head. Overall, entropy-based region grouping allows \ours~to dynamically allocate compute in refinement loops by assigning more compute to high-complexity regions.

\subsection{Content-Aware Region Pooling}
\label{sec:pooler}

While entropy-based region grouping determines which patch tokens should be merged and which should be retained as is, a concrete neural implementation is needed to map multiple tokens into a single token for each grouped region. The most straightforward baseline is average pooling, which simply uses the average features of all tokens in a region as the compressed token representation. However, it loses considerable spatial information and cannot distinguish the spatial organization of tokens. For example, the same grid of patch tokens yields the same averaged token after vertical flipping, horizontal flipping, or random shuffling, which is undesirable. To address this, we employ a lightweight MLP to encode this residual information.

In particular, given a region $R$ containing patch hidden states $h_1^1,h_2^1...$ obtained after the first dense loop, compression is performed as follows:

\begin{equation}
    q_R^0=\mathbb{E}_i[h_i]+F_3(\sum_{i\in R}\text{F}_1(h_i,i_x,i_y))+\text{F}_2(x,y,h,w)
    \label{eq:compression}
\end{equation}

where $F_1,F_2,F_3$ are distinct MLP projectors, $i_x,i_y$ are the relative coordinates of a patch in region $R$, $x,y$ are the global coordinates of region $R$ in the full image, and $h,w$ are the dimensions of the region. In practice, we always have $h=w$ by construction. Intuitively, the first term is the output of standard average pooling, the second term adds spatial information for each uncompressed token in the region, and the third term adds information about the location and size of the region with respect to the full image.

Given a final compressed state $q_R^K$ obtained after all compressed loops, the decompression process is defined as

\begin{align}
    h_i^K &=h_i^1+(q^k_R-q^1_R)\nonumber\\
  &  +F_4(F_3(q^k_R,i_x,i_y)-F_3(q^1_R,i_x,i_y))
   \label{eq:decompression}
\end{align}

where $F_3,F_4$ are distinct MLP projectors. The first term is a skip connection that prevents information loss during compression, the second term represents the refinement direction of the region representation $q_R$ after the compressed loops, and the final term is a position-specific refinement direction obtained through position-aware MLP projectors. As a special case, when a region $R$ consists of only one token, the compression and decompression projectors are skipped entirely to avoid unnecessary overhead.

Empirically, using Looped-DiT-B/16 as the base model, these MLP projectors add only 560k parameters, accounting for just 0.2\% of the base model size.

\begin{table*}[t]
\centering
\caption{\textbf{Text-to-Image-Generation on GenEval and Spatial GenEval Dataset.} We report text-to-image performance on GenEval and Spatial GenEval benchmarks.} 
\resizebox{\textwidth}{!}{%
\begin{tabular}{lcccccccccccccc}
\toprule
&GenEval $\uparrow$ & \multicolumn{11}{c}{SpatialGenEval$\uparrow$ }&  \multicolumn{2}{c}{Efficiency$\downarrow$} \\
\cmidrule(lr){2-2}
\cmidrule(lr){3-13}
\cmidrule(lr){14-15}
 & {Overall}
& Obj, & Attr.
& Pos. & Ori. & Layout
& Comp. & Prox. & Occ.
& Motion & Causal & {Overall}  & Parms & GFLOPS\\
\midrule
SD-1.5  \cite{rombach2022high}& 0.43 & 8.5 & 33.7 & 19.5 & 29.2 & 38.2 & 12.8 & 37.7 & 15.6 & 42.0 & 47.6 & 28.5 & 0.86B & - \\
PixArt-alpha \cite{chen2024pixart} &  0.48 & 20.9 & 49.3 & 29.2 & 43.1 & 45.3 & 16.2 & 45.9 & 21.5 & 52.9 & 57.3 & 38.2 & 0.6B & - \\
SD-XL \cite{podell2023sdxl} &  0.55 & 25.7 & 52.8 & 32.0 & 40.9 & 49.3 & 19.1 & 50.7 & 22.4 & 56.7 & 62.0 & 41.2 & 3.5B & - \\
Playground-v2.5 \cite{li2024playground} & - & 27.0 & 55.8 & 31.3 & 41.5 & 49.0 & 18.5 & 49.8 & 22.4 & 55.2 & 63.3 & 41.4 & 2.5B & - \\
SD-3-M  \cite{esser2024scaling-sd3}&  0.62 & 52.6 & 72.1 & 46.9 & 50.7 & 62.4 & 26.1 & 62.7 & 27.4 & 71.4 & 74.1 & 54.6 & 2B & - \\
SANA 1.5 \cite{xie2025sana}&  0.81 & 48.5 & 70.0 & 47.3 & 51.1 & 62.2 & 25.9 & 59.9 & 28.5 & 70.0 & 75.0 & 53.8 & 4.8B & - \\
FLUX.1-dev \cite{flux2024}&  0.68 & 51.7 & 73.8 & 50.0 & 55.5 & 66.7 & 28.2 & 62.9 & 28.9 & 73.1 & 73.8 & 56.5 & 12B & - \\
Qwen-Image \cite{wu2025qwen}&  0.87 & 61.0 & 77.2 & 55.6 & 56.7 & 69.7 & 28.6 & 67.7 & 30.8 & 78.1 & 80.2 & 60.6 & 20B & - \\
\midrule

MiniT2I-B/16 \cite{minit2i2026}
&  0.88
& 30.4 & 68.8
& 43.0 & 52.0 & 65.0
& 22.6 & 63.9 & 27.3
& 75.4 & 76.3 & 52.5  & 0.26B &  400 \\
Looped-DiT-B/16 \cite{chng2026looped} &  0.88 & 34.6 & 70.0 & 46.6 & 52.8 & 65.2 & 24.3 & 65.4 & 28.8 & 78.4 & 77.9 & 54.4 & 0.26B &  749 \\

\rowcolor{gray!20} 
C-Looped-DiT-B/16
&  0.88 
& {35.0} & {70.4}
& 45.2 & {53.7} & {68.7}
& {23.7} & {65.2} & {29.0}
& {77.2} & 76.1 & {54.4} & 0.26B &  434  \\
\bottomrule
\end{tabular}%
}

\label{tab:geneval}
\end{table*}

\section{Experiments}

\subsection{Setup}

We employ Looped-DiT-B/16 as the base model with $K=4$. Unless otherwise specified, we set CFG=5 and use 100 sampling steps during inference, following the baseline. To obtain C-Looped-DiT-B/16, we add compression and decompression modules to the base model architecture and train the model for 10k steps on the SFT mixture of the base model. The newly added MLP layers are randomly initialized, while all other parameters are initialized from the base model. The SFT data mixture follows the setup of Looped-DiT, which consists of images from FineT2I \cite{ma2026fine}, BLIP-3o-60k \cite{chen2025blip3}, ShareGPT-4o \cite{chen2025sharegpt}, and LAION DALLE-3 \cite{opendatasets_dalle3_dataset} at 512px resolution. By default, a 512px resolution image is patchified into $32\times32=1024$ patch tokens in Looped-DiT-B/16. During training, we randomly select a token budget $M$ in $[64,1024]$. At inference, we set $M=128$ unless otherwise specified.

During training, compression is performed using the proposed adaptive region grouping discussed in \cref{sec:pooling}. At inference, we use a one-step clean image prediction obtained by solving an ODE to determine the region pooling scheme. Since there is a potential train-test mismatch, we replace content-aware region pooling with random pooling for 10\% of the training batches so that the model can adapt to flexible pooling schemes that are not necessarily fully aligned with the training distribution. We defer additional optimization details to the Appendix.

\subsection{Main Results}

We evaluate \ours~on the GenEval \cite{ghosh2023geneval}, SpatialGenEval \cite{wang2026everything}, and DPG \cite{hu2024equipdpg} benchmarks. We report benchmark scores as well as GFLOPs per diffusion step as an efficiency metric. \cref{tab:geneval} shows results on the GenEval and SpatialGenEval benchmarks, while \cref{tab:dpg_loop_ablation} shows results on the DPG benchmark. Overall, \ours~achieves competitive performance compared with the Looped-DiT baseline while reducing GFLOPs by over 40\%, making it highly efficient. Comparing the Looped-DiT baseline with the loop-free MiniT2I-B/16 baseline, we find that the improvements from looping are most pronounced on the SpatialGenEval benchmark and less pronounced on GenEval. This may be attributed to the fact that prompts in GenEval are generally shorter and simpler, requiring less refinement. Comparing Looped-DiT and \ours, we find that \ours~retains the improvements from looping while reducing the compute overhead of looping from 87\% ($400\rightarrow$749 GFLOPS) to 9\% ($400\rightarrow$434 GFLOPS).

\begin{table*}[t]
\centering
\caption{\textbf{Text-to-Image Generation on DPG.} We report text-to-image performance on DPG benchmarks.}
\begin{tabular}{lcccccccc}
\toprule
& \multicolumn{6}{c}{DPG $\uparrow$} & \multicolumn{2}{c}{Efficiency $\downarrow$} \\
\cmidrule(lr){2-7}
\cmidrule(lr){8-9}
Model & Global & Entity & Attribute & Relation & Other & Overall & Parms & GFLOPS \\
\midrule
SD-1.5 \cite{rombach2022high}& 74.6 & 74.2 & 75.4 & 73.5 & 67.8 & 63.2 & 0.86B & - \\
PixArt-alpha \cite{chen2024pixart} & 75.0 & 79.3 & 78.6 & 82.6 & 77.0 & 71.1 & 0.6B & - \\
SD-XL \cite{podell2023sdxl} & 83.3 & 82.4 & 80.9 & 86.8 & 80.4 & 74.7 & 3.5B & - \\
Janus-Pro-1B \cite{chen2025janus} & 87.6 & 88.6 & 88.2 & 89.0 & 88.3 & 82.6 & 1B & - \\
FLUX.1-dev \cite{flux2024}& 74.4 & 90.0 & 89.0 & 90.9 & 88.3 & 83.8 & 12B & - \\
SD-3-M  \cite{esser2024scaling-sd3}& 87.9 & 91.0 & 88.8 & 80.7 & 88.7 & 84.1 & 2B & - \\
Janus-Pro-7B  \cite{chen2025janus}& 86.9 & 88.9 & 89.4 & 89.3 & 89.5 & 84.2 & 7B & - \\
Qwen-Image \cite{wu2025qwen} & 91.3 & 91.6 & 92.0 & 94.3 & 92.7 & 88.3 & 20B & - \\
\midrule
MiniT2I-B/16 \cite{minit2i2026} & 79.9 & 90.7 & 88.6 & 93.7 & 83.2 & 84.4 & 0.26B & 400 \\
LoopedDit-B/16 \cite{chng2026looped}& 83.3 & 92.6 & 90.0 & 93.9 & 86.4 & 86.9 & 0.26B & 749 \\
\rowcolor{gray!20}
C-LoopedDit-B/16 & 84.8 & 92.2 & 90.4 & 94.8 & 87.6 & 87.0 & 0.26B & 434 \\
\bottomrule
\end{tabular}%

\label{tab:dpg_loop_ablation}
\end{table*}

\subsection{Loop and SFT Controls}

Since \ours~is initialized from pretrained Looped-DiT, continued training can be a confounding factor in performance comparisons. To better validate the effectiveness of compression and looping, we conduct an SFT control experiment in which we simply fine-tune the base model for 10k steps without any architectural modifications. These results are shown in \cref{tab:loop_sft_ablation}. Overall, continued SFT training does not lead to further performance gains. This is expected since the base model has already undergone considerable training on the same data mixture. In a controlled comparison using the same checkpoint, the performance gain from looping in vanilla Looped-DiT is similar to that in \ours, with the latter being considerably more efficient.

\begin{table*}[t]
\centering
\caption{\textbf{Effect of Looping and SFT on Text-to-Image Generation.} Avg is the mean of the three benchmark scores, with raw GenEval scores before rounding multiplied by 100 to match the score range.}
\begin{tabular}{lcccccc}
\toprule
Model & Loop & GenEval $\uparrow$ & DPG $\uparrow$ & SpatialGenEval $\uparrow$ & Avg $\uparrow$ & GFLOPS $\downarrow$ \\
\midrule
Looped-DiT & - & 0.87 & 86.5 & 53.1 & 75.6 & 400 \\
Looped-DiT & $\checkmark$ & 0.88 & 86.9 & 54.4 & 76.3 & 749 \\
\midrule
Looped-DiT + SFT & - & 0.86 & 86.6 & 53.1 & 75.2 & 400 \\
Looped-DiT + SFT & $\checkmark$ & 0.88 & 87.0 & 54.1 & 76.4 & 749 \\
\midrule
C-Looped-DiT & - & 0.88 & 86.5 & 53.0 & 75.9 & 400 \\
\rowcolor{gray!20}
C-Looped-DiT & $\checkmark$ & 0.88 & 87.0 & 54.4 & 76.4 & 434 \\
\bottomrule
\end{tabular}%

\label{tab:loop_sft_ablation}
\end{table*}

\begin{figure}[htb!]
    \centering
    \includegraphics[width=1.0\linewidth]{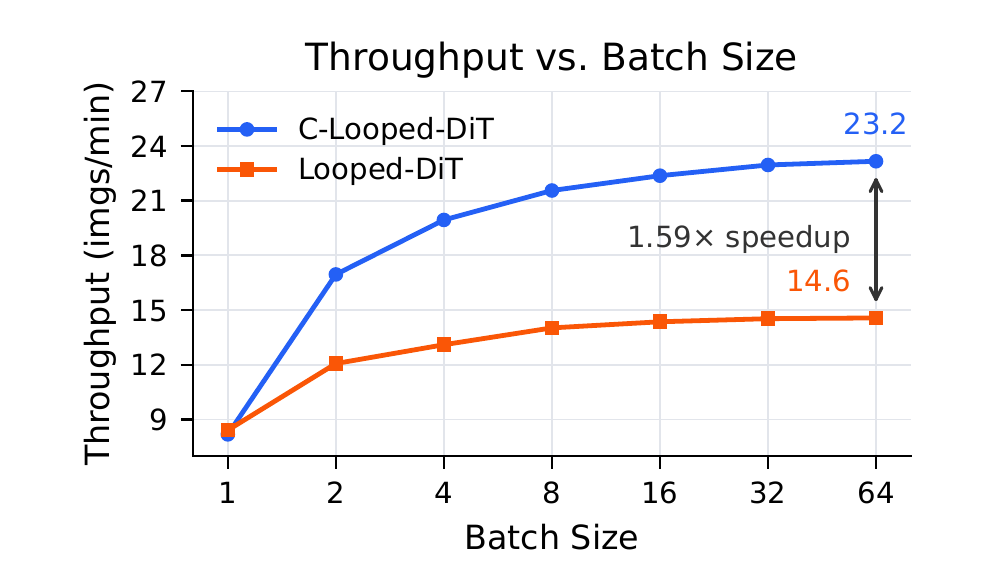}
    \caption{\textbf{Throughput of \ours~at Different Batch Sizes.} We measure the throughput of \ours~at various generation batch sizes on a single NVIDIA A6000 GPU. At large batch sizes, the workload becomes compute-bound, and \ours~achieves up to a 1.59$\times$ speedup. Both models use 100 denoising steps per image for this comparison.}
    \label{fig:throughput}
\end{figure}

\subsection{Efficiency}

While we have shown that \ours~leads to considerable savings in terms of FLOPs, such savings do not necessarily translate directly into higher empirical sampling throughput due to GPU utilization patterns. In \cref{fig:throughput}, we visualize the throughput at different batch sizes. At a batch size of 1, \ours~actually has lower throughput than vanilla Looped-DiT because it does not change the sequential nature of looped computation, leading to GPU underutilization. However, as we increase the batch size, the workload becomes compute-bound, and the benefits of reducing the number of tokens in refinement passes become more apparent. In particular, at a batch size of 64, \ours~achieves 1.59$\times$ the throughput of Looped-DiT. These results suggest that \ours~is more practical in large-scale serving settings with sufficiently large batch sizes.

\subsection{Qualitative Comparison}

\begin{figure}
    \centering
    \includegraphics[width=1.0\linewidth]{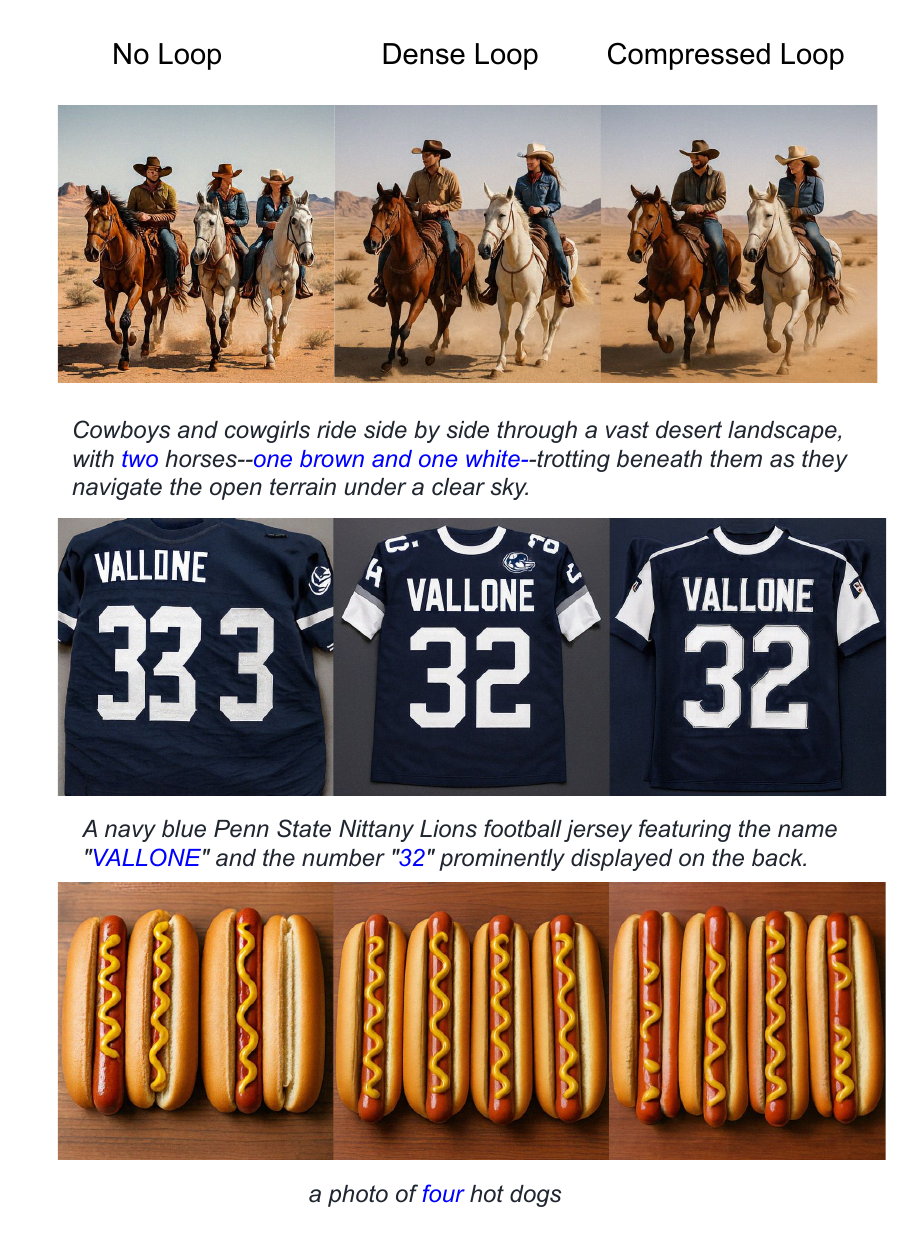}
    \caption{\textbf{Qualitative Results.} We show images generated using the same checkpoint, prompt, and initial noise under three settings. No Loop does not perform any looping. Dense Loop follows the vanilla Looped-DiT design and processes all tokens uniformly, which is achieved by setting the budget to $M=1024$ for \ours. Compressed Loop employs the proposed adaptive region grouping, which prioritizes compute for high-complexity regions.}
    \label{fig:qualitative}
\end{figure}

In \cref{fig:qualitative}, we provide qualitative results of \ours~by comparing images sampled with no loop refinement, compressed loop refinement, and dense loop refinement under matched prompts and initial noise. Results show that both versions of looped refinement improve upon the loop-free baseline in terms of prompt alignment, counting, and text rendering. The performance of compressed loops is comparable to that of dense loops, despite using considerably less compute. These results validate our hypothesis that spatially uniform compute allocation in looped refinement is suboptimal.

\subsection{Ablation Studies}

In this section, we report comprehensive ablation studies on various key design choices to highlight their effectiveness.

\textbf{Token Budget M.} In Table \ref{tab:token_ablation}, we study the effect of varying the token budget $M$. We report the average score across all three benchmarks and the SpatialGenEval score, which highlights the improvements from looped refinement. The average score is also plotted in \cref{fig:teaser}. Overall, varying the token budget $M$ offers a smooth compute-quality tradeoff between no looping and dense looping. Most of the performance gains from looping can be retained even at $M=128$, using only $1/8$ of the tokens compared with dense looping. We also note that at $M=64$, no additional tokens are allocated beyond the $8 \times 8$ grid, and compression is effectively a $4\times$ downsampling operation.

\begin{table}[h]
\centering
\caption{\textbf{Effect of Token Count.} We report the average performance of three benchmarks as well as SptaialGenEval score.}
\begin{tabular}{lccc}
\toprule
$M$ & SpatialGenEval $\uparrow$ & Avg $\uparrow$ & GFLOPS $\downarrow$ \\
\midrule
no loop & 53.0 & 75.9 & 400 \\
64 & 53.9 & 75.8 & 416 \\
128 & 54.4 & 76.4 & 434 \\
256 & 54.4 & 76.6 & 481 \\
512 & 54.3 & 76.6 & 591 \\
1024 & 54.7 & 76.6 & 749 \\
\bottomrule
\end{tabular}

\label{tab:token_ablation}
\end{table}

\textbf{The Necessity of the First Dense Loop.} Given the effectiveness of \ours, one might be tempted to replace the first dense loop with a compressed loop to achieve even greater efficiency improvements. We explore this setting, denoted as \ours' in \cref{tab:loop_type_ablation}. Results show that using only compressed loops leads to considerable performance degradation. We note that in this setting, \ours'~is essentially a straightforward application of token compression to Looped-DiTs. Our results are consistent with a concurrent work \cite{kara2026budgetpix} on token compression for non-looped DiTs, which shows that token compression leads to some performance degradation at extreme compression rates. By contrast, \ours~can retain most of the performance gains because it only compresses subsequent refinement loops.

\begin{table}[h]
\centering
\caption{\textbf{Effect of Loop Type. }Comp. indicates fully compressed loop with no dense initial loop.}
\begin{tabular}{llccc}
\toprule
Model & Loop & Spatial. $\uparrow$ & Avg $\uparrow$ & FLOPS $\downarrow$ \\
\midrule
Looped-DiT & dense & 54.4 & 76.3 & 749 \\
C-Looped-DiT & mixed & 54.4 & 76.4 & 434 \\
 & none & 53.0 & 75.9 & 400 \\
C-Looped-DiT$^{\prime}$ & comp. & 47.2 & 65.9 & 344 \\
\bottomrule
\end{tabular}%
\label{tab:loop_type_ablation}
\end{table}

\textbf{Pooler Design and Region Grouping.} We explore several alternative designs for the pooler architecture beyond the MLPs specified in \cref{sec:pooler}. In particular, we explore simple average pooling and an attention-based alternative using a small Q-Former \cite{li2023blip} with a single learnable query to compress a variable-sized region into a single token. These results are shown in Table \ref{tab:pooler_ablation}. We also explore several alternative designs for our entropy-based grouping, including a uniform grid and global attention pooling with $M$ learnable queries. Results are shown in Table \ref{tab:region_ablation}. Overall, the proposed entropy-based grouping and MLP pooler achieve the best performance.

\begin{table}[t]
\centering
\caption{\textbf{Effect of Pooler Architecture.} We show results of adopting different pooler architecture.}
\begin{tabular}{lcccc}
\toprule
Pooler & GenEval $\uparrow$ & DPG $\uparrow$ & Spatial. $\uparrow$ & Avg $\uparrow$ \\
\midrule
avg pool & 0.87 & 86.6 & 54.1 & 76.0 \\
attention & 0.87 & 84.9 & 54.2 & 75.4 \\
MLP & 0.88 & 87.0 & 54.4 & 76.4 \\
\bottomrule
\end{tabular}%

\label{tab:pooler_ablation}
\end{table}

\begin{table}[t]
\centering

\caption{\textbf{Effect of Region Grouping.} We show results of adopting different region merging policy.}
\begin{tabular}{lcccc}
\toprule
Region & GenEval $\uparrow$ & DPG $\uparrow$ & Spatial. $\uparrow$ & Avg $\uparrow$ \\
\midrule
Grid & 0.88 & 85.3 & 53.6 & 75.5 \\
Query & 0.88 & 86.2 & 53.8 & 75.8 \\
Entropy & 0.88 & 87.0 & 54.4 & 76.4 \\
\bottomrule
\end{tabular}%

\label{tab:region_ablation}
\end{table}
\section{Conclusion and Future Work}

In conclusion, we propose \ours, a novel optimization for Looped Diffusion Transformers. It reduces compute overhead by dynamically allocating compute in refinement loops through an entropy-based region pooling approach that assigns more compute to high-complexity regions than to low-complexity ones. Experiments show that \ours~retains the performance gains of looped refinement while reducing compute cost by over 40\%, achieving $1.59\times$ the throughput at high GPU utilization. These results demonstrate that \ours~is an effective and efficient alternative to vanilla dense Looped-DiTs. Despite these promising results, several key limitations remain. In particular, \ours~does not provide a speed advantage at small batch sizes despite its lower compute cost. In future work, we will explore further optimizations for small-batch settings by designing more efficient operations and implementing optimized fused kernels.


{
    \small
    \bibliographystyle{ieeenat_fullname}
    \bibliography{main}
}
\clearpage
\setcounter{page}{1}


\section{Additional Technical Details}

\subsection{Region Grouping}

In this section, we formalize the proposed entropy-based region grouping algorithm as below. 

\begin{algorithm}[h]
\caption{Entropy-based region grouping}

\label{alg:entropy_region_grouping}
\small
\textbf{Input:} RGB image $Y\in[0,255]^{512\times 512\times3}$; token budget $M$ s.t. $64\le M\le1024$.
\par\smallskip
\textbf{Output:} Regions $\mathcal R$ and patch-to-region map $a$.
\par\smallskip
\noindent Partition the image $Y$ into an 2D grid of patches.\par
\noindent Partition the patch grid into $8\times8$ equal regions $\mathcal R$.\par
\noindent\textbf{while} $|\mathcal R|+3\le M$  \textbf{do}\par
\noindent\quad $\mathcal C\gets\{R\in\mathcal R: |R|>1\}$.
    \Comment{Splittable regions} \par
\noindent\quad $R^*\gets\arg\max_{R\in\mathcal C}\operatorname{Entropy}(R)$.\par
\noindent\quad $\{R_1,R_2,R_3,R_4\}\gets\operatorname{Split}_{2\times2}(R^*)$.\par
\noindent\quad $\mathcal R\gets(\mathcal R\setminus\{R^*\})\cup\{R_1,R_2,R_3,R_4\}$.\par
\noindent\textbf{end while}\par
\noindent Set $a(i)=j$ for every patch $i\in R_j$.\par
\noindent\textbf{return} $\mathcal R,a$.\par
\end{algorithm}

In our specific implementation, the embedding layer converts a 512px-resolution image $Y$ into $32\times32$ patches. This is partitioned into $8\times8$ initial regions $\mathcal{R}$ where each region correspond to $4\times4$ dense patches. We keep expanding $\mathcal{R}$ by repetitively select the splittable region with the highest entropy and break it down into $2\times2$ sub-regions.  Each step increases the total region count by 3, until the token budget $M$ is reached.

Importantly, while the entropy is based on raw image pixels in $Y$, the region grouping is aligned to patches. The size of region $|R|$ is defined as the number of patches in the region. We do not further split a region of size one even if it has the highest entropy among all regions.

\subsection{Pooler Architecture}

\begin{figure}[h]
    \centering
    \includegraphics[width=1.0\linewidth]{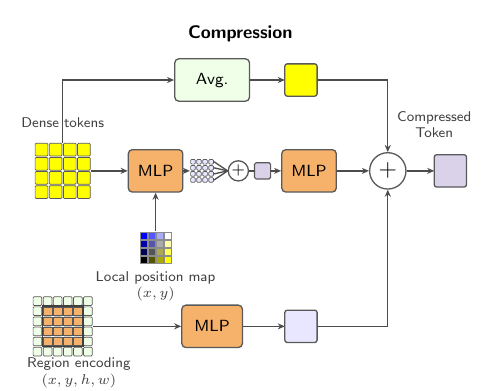}
    \caption{\textbf{Architecture of the Compression Module}}
    \label{fig:compression_appendix}
\end{figure}

In this section, we provide a detailed account of the compression and decompression module. 

\textbf{Compression Module}: The architecture is illustrated in Figure \ref{fig:compression_appendix}. As noted in \cref{eq:compression}, the output of compression is the sum of three terms. The first term is the averaged features of all tokens in the region. The second terms encode additional information about the relative positions of each token in the region. The third term encodes the size of global position of the region in relation to the whole image. 

\begin{figure}[t]
    \centering
    \includegraphics[width=1.0\linewidth]{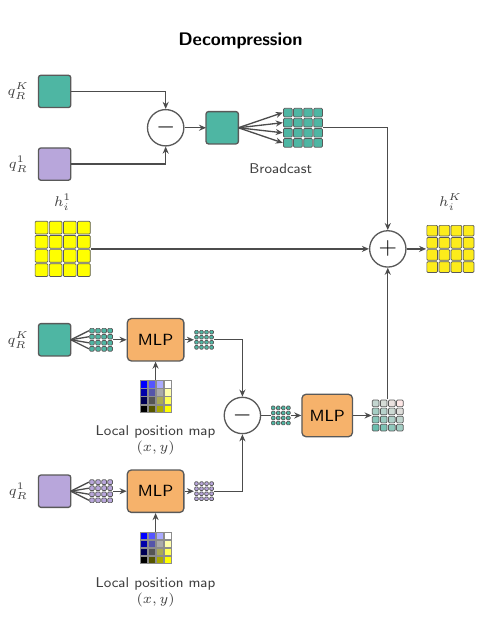}
    \caption{\textbf{Architecture of the Decompression Module}}
    \label{fig:decompression_appendix}
\end{figure}

\textbf{Decompression Module}: The architecture is illustrated in Figure \ref{fig:decompression_appendix}. As noted in \cref{eq:decompression}, the output of decompression model is also the sum of three terms. The first term is the skip connection $h_i^1$ from the dense per-patch representation before the compressed refinement loops, the second term adds a uniform residual $q_R^k-q_R^1$, which is the update direction of the region representations in compressed refinement loops, to all tokens in the region. As this operation broardcast the refinements in compressed region tokens back to the uncompressed dense patch tokens, all tokens in the same region will receive the same update vector. To address this limitation and make the model more expressive, a third term is added to include a per-patch correction to each dense token.

\subsection{Experiment Setup}

In this section, we list the training hyperparameters in \cref{tab:hp1}. We employ the AdamW optimizer with a learning rate of $10^{-5}$. The global batch size is 256. During training, the token budge $M$ is randomly selected in the range of [64,1024]. For 10\% of the batches, we use random compression as opposed to the entropy-based algorithm to account for potential train-inference mismatch. In particular, this is achieved by selecting $R^*$ in \cref{alg:entropy_region_grouping} uniformly at random from splittable regions $\mathcal{C}$ as opposed to the one with highest entropy

\begin{table}[h]
\centering
\caption{\textbf{Training configurations for Text-to-Image tasks.}}
\label{tab:hp1}
\begin{tabular}{lcHH}
\toprule

Learning Rate & $1 \times 10^{-5}$  & $1 \times 10^{-5}$ & $2 \times 10^{-5}$ \\
Steps & 10,000 & 100k & 100k \\
$\beta_1$ & 0.99 &0.99  & 0.99 \\
$\beta_2$ & 0.999 &0.999  & 0.999 \\
optimizer & AdamW & AdamW & AdamW \\
Warmup & 200  & Cosine & Cosine \\
\midrule
Base Model Size & 0.26B & 8B & 10.4B \\
Compression Model Size & 560k & 8B & 10.4B \\
Global Batch Size & 256 & 256 \\
Token Budget M (Training)& [128,1024] & 256 \\
\multirow{2}{*}{Compression Algorithm}
& \multicolumn{1}{l}{90\% Entropy} & \multirow{2}{*}{256} \\
& \multicolumn{1}{l}{10\% Random} & \\
\bottomrule
\end{tabular}%

\end{table}

\subsection{Compute Cost}

We use NVIDIA A6000 GPUs for all experiments, including training and inference. Training was conducted with 8 GPUs and takes 15 hours per run, which is modest compared to the pretraining cost of Looped-DiT baseline,

\subsection{Dataset.}

We followed the setup of \ours, which includes the following dataset in the training mix. 
\begin{table}[h]
    \centering
       \caption{\textbf{List of Training Datasets}}
    \begin{tabular}{cc}
     
    \toprule
       Dataset  & Size \\
       \midrule
      FineT2I\cite{ma2026fine}   & 6,314,117 \\
       ShareGPT-4o \cite{chen2025sharegpt}   & 41,356 \\
        BLIP-3o-60k \cite{chen2025blip3}   & 58,859 \\
        DALL·E3 \cite{opendatasets_dalle3_dataset}  & 19,024 \\
      \bottomrule
    \end{tabular}
    \label{tab:dataset}
\end{table}

\section{Additional Experiment Results}

\subsection{Training Algorithm.}

\begin{table}[ht]
\centering

\caption{\textbf{Training Algorithm Ablations.} We compare the vanilla \ours's setup (Baseline) against three alternatives. The first alternative removes the 10\% chance that regions are compressed randomly. The second alternative only uses random region compression. The last alternative uses a fixed M as opposed to uniformly sample from [64,1024] at each training step.}
\begin{tabular}{lcccc}
\toprule
Region & GenEval $\uparrow$ & DPG $\uparrow$ & Spatial. $\uparrow$ & Avg $\uparrow$ \\
\midrule
Baseline & 0.88 & 87.0 & 54.4 & 76.4 \\
100\% Rand & 0.87 & 85.9 & 53.4 & 75.5 \\
0\% Rand & 0.88 & 86.1 & 53.8 & 75.8 \\
Fixed-M & 0.88 & 87.1 & 54.2 & 76.6 \\
\bottomrule
\end{tabular}%

\label{tab:training_ablation}
\end{table}

We conducted additional ablation studies on training setup and reprot results in \cref{tab:training_ablation}. 

\textbf{Random Region Compression}. Our training design use random region grouping for 10\% of the training steps. We explored alternative versions with 0\% and 100\%. Using 0\% results in significantly worse performance, which can be explained by the train-inference gap. In particular, at training time the entropy is computed on high-quality real images. However, at inference, the entropy is computed on one-step clean image predictions obtained by solving the ODE, which can be low-quality and blurry in early steps. Using 100\% leads to the worst performance, which is expected since it may compress high complexity regions that need careful refinement.

\textbf{Fixing M.} In the fixed-M experiment, we fix the token budget M to a constant as oppose to dynamically sample a value between [64,1024] at each training step. Experiment results show that this leads to slightly better overall performance on average. However, it should be noted that fixing M in the training removes the capability of dynamically specify a sampling budget at inference. By contrast, C-Looped-DiT can achieve flexible speed-quality tradeoff catering for different application scenarios by controlling M at inference time. As a special case, we can set M=1024 to recover the dense loop. Nevertheless, these experiments show that it is possible to finetune a specialized model for a given token budget $M$ to further improve the performance of \ours.

\subsection{Additional Qualitative Comparisons}

\begin{figure*}[ht]
    \centering
    \includegraphics[width=0.9\linewidth]{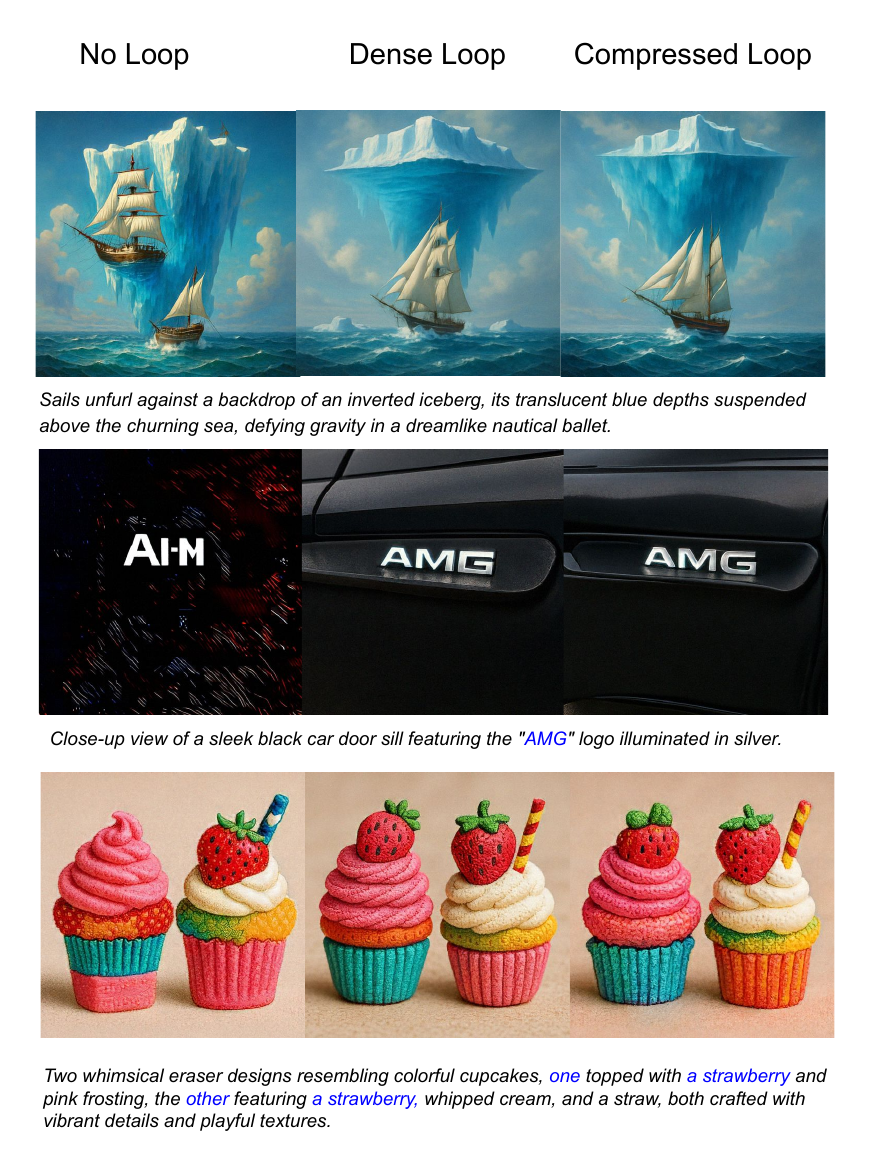}
    \caption{\textbf{Qualitative Comparison.} Images are generated from the same prompt and seed.}
    \label{fig:qual1}
\end{figure*}

\begin{figure*}[ht]
    \centering
    \includegraphics[width=0.8\linewidth]{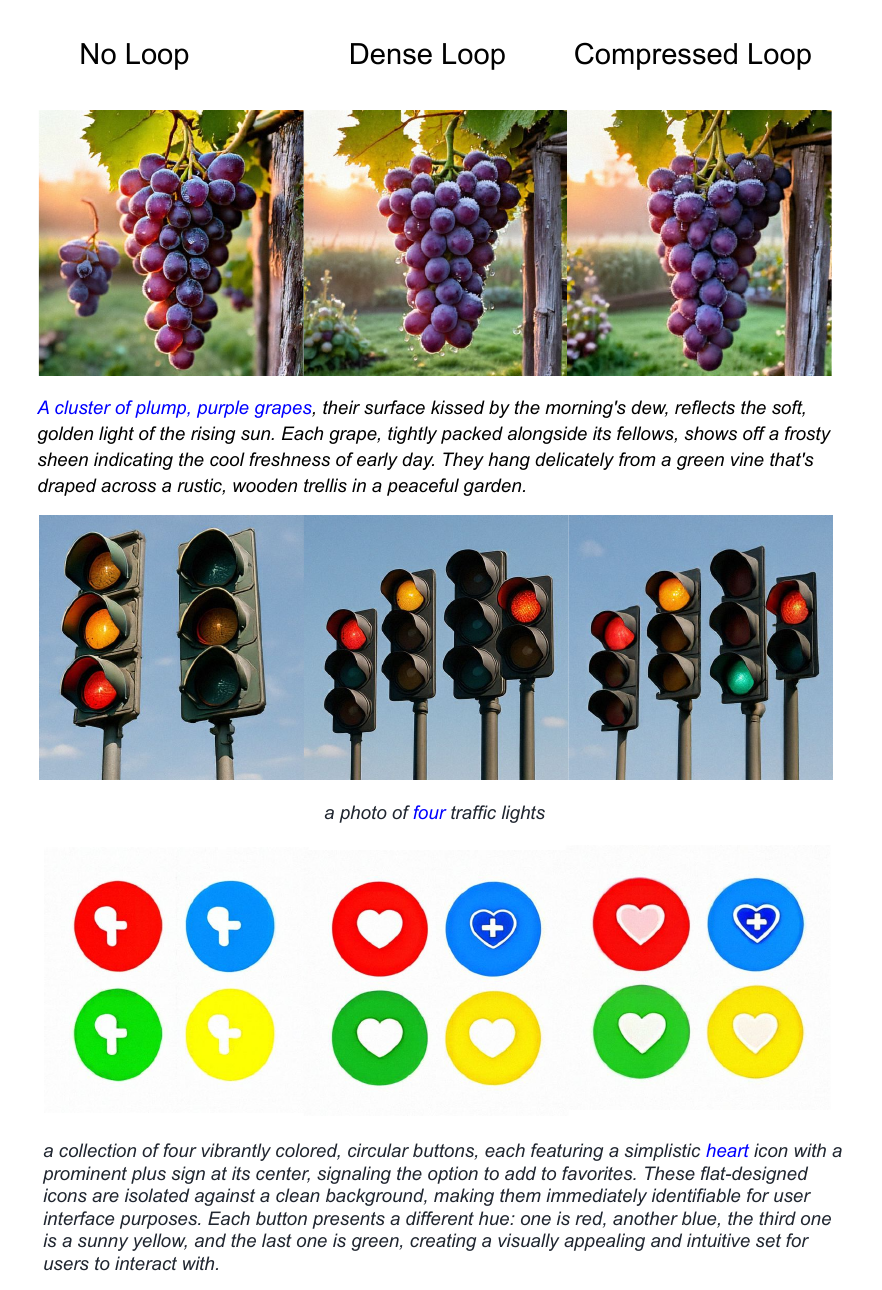}
    \caption{\textbf{Qualitative Comparison.} Images are generated from the same prompt and seed.}
    \label{fig:qual2}
\end{figure*}

We show additional qualitative comparisons in Table \cref{fig:qual1} and \cref{fig:qual2}. These results show that \ours~can maintain the quality of dense loop baseline in terms of object fidelity, prompt alignment, and text rendering while saving considerable computation computes.

\section{Limitations and Future works}

Despite considerable efficiency gains of \ours, our method has several limitations.

First, as noted in the main paper, the reduced GFLOPs only translate to higher throughput in compute-bound scenarios at large batch sizes because reducing token counts in refinement passes does not change the sequential dependence of looped computations. We will explore optimized kernels in future to further optimize hardware utilization at low batch sizes.

Second, while we achieve considerable speedups through token compression, the number of steps remain a considerable factor in the total compute cost. We highlight that \ours~focuses on architecture changes that reduce the cost per denoising steps, which is orthogonal to few-step distillation literature that focuses on reducing the number of denoising steps per image. We will explore combining token compression with few-step distillation to further improve efficiency.

Finally, \ours's experiments are based on the 0.26B Looped-DiT architecture because looped diffusion is a relatively new line of literature with no larger pretrained models. We will explore applying \ours~to more architectures and larger models as more  open-sourced looped diffusion models become available.

\clearpage

\end{document}